\documentclass[11pt]{article}

\usepackage[preprint]{neurips_2023}

\usepackage{times}
\usepackage{latexsym}
\usepackage{amsmath}
\usepackage{hyperref}
\usepackage{dsfont}
\usepackage{amsmath,amsfonts,amssymb,amsthm}
\usepackage[T1]{fontenc}

\usepackage[utf8]{inputenc}

\usepackage{microtype}

\usepackage{inconsolata}

\usepackage{graphicx}
\usepackage{booktabs}
\usepackage{soul}

\usepackage{mathtools}
\usepackage{multirow}
\usepackage{tcolorbox}
\usepackage{enumitem}
\usepackage{url}
\usepackage{tikz}
\usetikzlibrary{calc}
\usepackage{xcolor}

\definecolor{modelblue}{RGB}{31,119,180}
\definecolor{modelred}{RGB}{214,39,40}
\definecolor{modelgreen}{RGB}{44,160,44}
\definecolor{modelorange}{RGB}{255,127,14}
\definecolor{modelpurple}{RGB}{148,103,189}

\tcbuselibrary{skins}

\title{CCVABench: Evaluating Virtual Agents in Telecom Contact Centers under Standard Operating Procedures}

\author{Zhijian Chen$^*$, Rui Huang$^*$,  
Antonio De Domenico$^+$, Jingxuan Li$^*$,  \\ {\bf Mohamed Sana$^+$,  Xudong He$^*$, Judith Zhang$^*$, Fengkai Liu$^*$,} \\ {\bf  Nicola Piovesan$^+$, Weiguo Tan$^*$, Xiaoqian Chai$^*$, Zhimeng Zhong$^*$} \\
        $^*$Huawei Technologies, China \\
         $^+$ Huawei Technologies, Paris Research Center}
\begin{document}

\maketitle

\begin{abstract}
Contact centers play a role in connecting organizations with their customers and the introduction of LLM-driven Virtual Agents offers substantial commercial potential. However, customer service is fundamentally a complex multi-objective task: Virtual Agents must not only resolve customer requests but also adhere to established Standard Operating Procedures (SOPs). Existing benchmarks primarily focus on task completion, largely overlooking this crucial aspect of procedural compliance. To address this gap, {we introduce CCVABench, a benchmark for measuring both task completion and SOP compliance in telecom contact centers.}
{Each benchmark task combines one or more SOPs represented as directed graphs, a case-specific simulated customer, deterministic tools, expected tool-calls and conversational sub-goals.}
CCVABench evaluates agent interaction trajectory against discrete \textit{Tool-Call} Requirements and continuous conversational \textit{Sub-Goal} Requirements, enabling assessment of both task completion and adherence to customer service SOPs. The result of the experiment reveals significant compliance challenge for Virtual Agents and identifies different limitations of the agent. SOPs (in form of skills) and tasks are open-sourced.\footnote{\url{https://anonymous.4open.science/r/CCVA-70CF/}}
\end{abstract}

\section{Introduction}
Contact centers are a primary interface between organizations and their customers. LLM-driven agents can potentially improve service availability, reduce waiting time, and automate routine operations. Correspondingly, recent benchmarks evaluate customer-service agents on task completion, tool use, knowledge integration, and conversational interaction \citep{gao2026olabench,li2025sopbench,xiao-etal-2024-flowbench,yao2024tau,barres2025tau2,shi2026tau,ray2026tauvoicebenchmarkingfullduplexvoice}.

However, customer service poses unique challenges distinct from general-purpose AI Agent scenarios, which are typically aligned to be outcome-driven, where agents often seek the shortest path to fulfill a user's request. In contrast, customer service is fundamentally a multi-objective optimization task, where Virtual Agents must strictly adhere to the contact center Standard Operating Procedures (SOPs) to address customer's requests. The correctness of the process indicating the controllability as well as behavioral determinism of the Agent, is just as critical as the final outcomes.

Although task completion and procedural compliance naturally align in standard inquiries, they frequently conflict in cases containing exception situation such as unverified customer identities or insufficient permissions. Driven by their helpfulness instinct, general-purpose AI Agents would likely take shortcuts, bypass necessary security check or hallucinate workarounds to force task completion~\citep{jha2026agentmeltdownsroadhell}. Conversely, contact center SOPs mandate that Virtual Agents must suppress their instinct and deterministically navigate to specific service workflow. This requires Virtual Agents to carefully balance task completion objective with procedural compliance objective when deployed in production. Existing benchmarks primarily focus on task completion while largely neglecting the crucial aspect of procedural compliance.

\begin{figure*}[!t]
    \centering
    \includegraphics[width=0.9\linewidth]{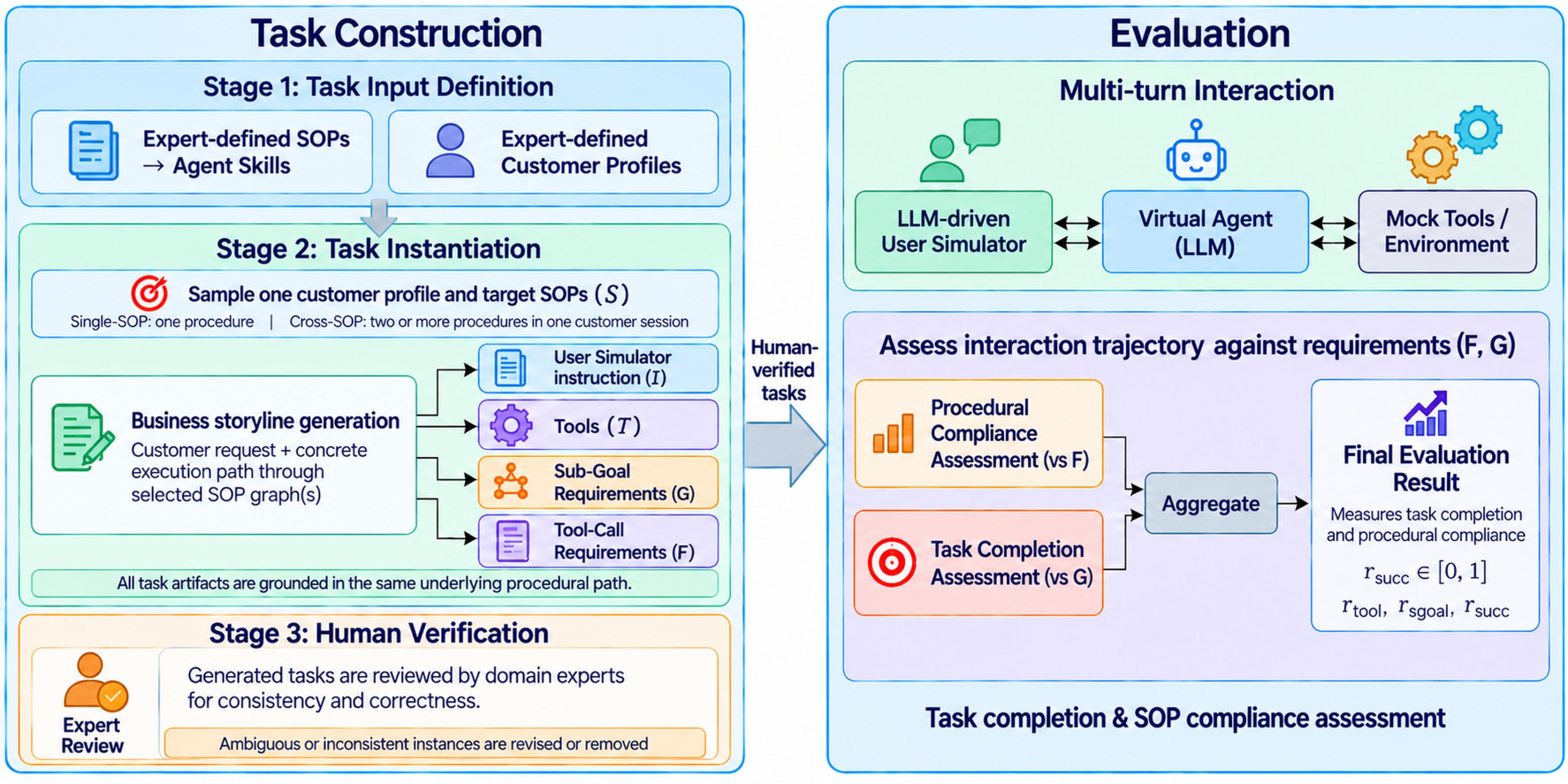}
    \caption{
    CCVABench Framework.} 
    \label{fig:ccvabench_framework}
\end{figure*}

{To address this gap, we introduce \textbf{CCVABench} (\textbf{C}ontact \textbf{C}enter \textbf{V}irtual \textbf{A}gent \textbf{Bench}mark), a novel benchmark that models telecom contact-center tasks and evaluates Virtual Agents along two dimensions: task completion and procedural compliance. CCVABench is built on an extensible framework comprising four stages:
(1) \textbf{Task Input Definition:} we first define the SOPs and customer profiles used to construct benchmark tasks;
(2) \textbf{Task Instantiation:} the framework samples a set of target SOPs and a customer profile, and generates each task in two steps: (a) it derives a business storyline; (b) it specifies the procedural sub-goals, i.e., the \textit{Sub-Goal} Requirements, and the expected tool calls and their mock results to accomplish these sub-goals under the target SOPs, i.e., the \textit{Tool-Call} Requirements; (3) \textbf{Human verification:} Generated tasks are reviewed by domain experts to ensure consistency and correctness across the benchmark tasks. (4) \textbf{Evaluation:} the interaction trajectory between the Virtual Agent and a User Simulator is assessed against these requirements to measure both task completion and procedural compliance.}

Our contributions are summarized as follows:
\begin{itemize}
    \item We identify and formalize customer service tasks through SOPs.
    \item We design an extensible task-construction framework, paving the way for modeling Virtual Agent capabilities in real-world contact centers.
    \item We introduce CCVABench, a novel benchmark that jointly evaluates the task completion and procedural compliance capabilities of Virtual Agents.
    \item We conduct a thorough evaluation of Virtual Agents on telecom contact-center tasks.
\end{itemize}

\section{Related Works}

\subsection{Customer Service Benchmark}
Driven by AI Agent Benchmark advancements \citep{liu2023agentbench,ma2024agentboard,wang2025mcpbench,tbench_2025, xbench, huang-etal-2026-crmarena-pro}, customer service benchmarks have evolved from single-turn question answering \citep{huang-etal-2025-crmarena} to complex, multi-turn task-oriented environments. \citet{yao2024tau} introduces $\tau$-bench to evaluate Virtual Agents in retail and airline domains under multi-turn settings. In $\tau^2$-bench, \citet{barres2025tau2} introduces a dual-control Dec-POMDP environment where both a Virtual Agent and the User Simulator possess distinct toolsets to collaboratively troubleshoot telecom issues, exposing the coordination and communication bottlenecks of decentralized systems.

Despite increasing simulation realism, existing benchmarks fundamentally treat customer service as a single-objective problem focused purely on direct task completion. They overlook the multi-objective nature of real-world customer service task, where Virtual Agents must carefully balance customer satisfaction with strict adherence to contact center's SOPs. CCVABench explicitly bridges this gap by formalizing the customer service as a multi-objective optimization task and evaluating the task completion capability of Virtual Agents alongside their procedural compliance capability.

\subsection{Benchmark with Procedural Knowledge}
Ensuring that AI Agents strictly adhere to specific workflows or SOPs is a prerequisite for their safe deployment in real-world scenarios. Consequently, integrating explicit workflow or procedural knowledge into agent planning has gained traction. \citet{xiao-etal-2024-flowbench} systematically formalized workflows across text, code, and flowcharts to evaluate planning capabilities across formats. \citet{li2025sopbench} transformed SOP code program into a directed graph of executable functions and utilized the original code as oracle rule-based verifiers to assess compliance.
\citet{li2025sopbench} provides a robust framework for assessing constraint satisfaction; however, it primarily focuses on precondition-based workflows, e.g., verifying a student's prerequisite courses before declaring a minor. In contrast, customer service SOPs frequently involve conversational constraints. CCVABench extends Virtual Agents evaluation by integrating SOPs into task design and evaluates both discrete \textit{Tool-Call} and continuous conversational \textit{Sub-Goal} Trajectories, CCVABench comprehensively assesses the Virtual Agent's ability to accurately complete customer tasks while adhering to customer service SOPs.

\section{CCVABench}
\label{sec:ccvabench}

{CCVABench evaluates whether a contact-center Virtual Agent can resolve customer requests while complying with the governing SOPs. Successful task completion alone is insufficient if the agent violates required procedural steps, such as identity verification, eligibility checks, or mandatory disclosures.}

{This section describes CCVABench in two parts: benchmark construction and Virtual Agent evaluation methodology (Fig.~\ref{fig:ccvabench_framework}). The User Simulator, SOPs, tools, and judges constitute the evaluation environment, while the Virtual Agent is the sole system under evaluation. Performance is assessed jointly on operational execution and conversational/procedural compliance.}



\subsection{Task Definition}
\label{sec:problem_formulation}

Each CCVABench task is defined as
\begin{equation}
    x=(I,\mathcal{S},\mathcal{T},\mathcal{R}),
\end{equation}
where $I$ is the user-simulation instruction, $\mathcal{S}$ is the set of available SOPs, $\mathcal{T}$ is the set of deterministic tools, and {$\mathcal{R}$ specifies the task requirements, which comprises a set of required tool actions, conversational and procedural sub-goals that the virtual agent must comply to.}


\paragraph{User and User Simulator.}
The user represents the customer whose service request must be handled by the agent. During evaluation, the user is mimicked by an LLM-based User Simulator $U$. The simulator receives expert-defined, task-specific instruction $I$, which specifies the customer profile, issue, goals, relevant information, and behavioral strategy (see the User Simulator Configuration in the task described in Appendix \ref{sec:ccvabench_test_case}).
In each task, the simulator generates the customer utterances observed by the Virtual Agent. 

\paragraph{Standard Operating Procedures.}\label{sec:sop_graph}
Each SOP is represented as a directed graph $S=(V,E)$, where each node $v\in V$ represents a procedural step and each edge $e\in E$ specifies a transition condition (see Fig.\ref{fig:SOP_graph} in Appendix \ref{sec:SOP_graph}).

A node may require the Virtual Agent to collect information, verify authorization, invoke a tool, inspect a tool result, request confirmation, communicate a mandatory condition, reject an invalid request, or escalate the interaction. The graph includes both normal execution paths and exception paths, such as failed identity verification, insufficient authorization, account restrictions, or unsuccessful tool execution.

\paragraph{Tools.}
The tool set $\mathcal{T}$ defines the operational interface available to the Virtual Agent. Tools may query account information, check eligibility, verify service availability, submit a transaction, or create a support ticket.
Tool behaviour is deterministic within each task. Thus, Virtual Agents evaluated on the same task encounter identical operational conditions.

\paragraph{Task requirements.} {The task requirements specify the requirements (see Appendix \ref{sec:ccvabench_test_case}) against which the Virtual Agent is evaluated. We partition these requirements into $\mathcal{R}=(F,G)$, where
\begin{equation}
    F=\{f_j\}_{j=1}^{m},
    \quad
    G=\{g_i\}_{i=1}^{k}.
\end{equation}
Each $f_j$ specifies a required tool invocation, including the tool, its expected arguments, and any ordering or execution conditions. For example, the procedure may require an eligibility check before a transaction is submitted or an escalation call after troubleshooting fails.
Each $g_i$ specifies a mandatory conversational or procedural outcome, such as collecting consent, verifying authorization, communicating a tool result, explaining a failed prerequisite, or providing an escalation path.
The two sets are complementary: $F$ captures operational execution, whereas $G$ captures conversational and procedural compliance.}

\subsection{Task Construction}
\label{sec:scenario_construction}


{CCVABench constructs each task from expert-defined telecom SOPs and customer profiles. The construction pipeline consists of task input definition, task instantiation, and human verification.}

\paragraph{Task input definition.}
{Domain experts define the SOPs and customer profiles used to construct benchmark tasks. SOPs are formalized as the procedural graphs described in Section~\ref{sec:problem_formulation} and converted into corresponding Agent Skills (see Appendix~\ref{sec:ccvabench_agent_skill}). Customer profiles specify reusable customer characteristics, such as account context, service history, behavioral traits, and communication preferences. These expert-defined assets constitute the source pool from which individual tasks are instantiated.}

\paragraph{Task instantiation.}
{For each task, the construction framework samples one customer profile and target SOPs $\mathcal{S}$ (see Fig.~\ref{fig:ccvabench_testcase_gen} in Appendix~\ref{sec:testcase}). A Single-SOP task involves one service procedure, whereas a Cross-SOP task combines two or more procedures within the same customer session.}

{Conditioned on the selected profile and SOPs, an LLM generates a business storyline that specifies the customer request and a concrete execution path through the selected SOP graph or graphs. The storyline is then converted into the task-specific User Simulator instruction ($I$).}

{The selected execution path is also used to instantiate the deterministic tool behavior in ($\mathcal{T}$) and the task requirements ($\mathcal{R}$). Consequently, the User Simulator instruction, tool outcomes, and evaluation requirements are all grounded in the same underlying procedural path. The resulting task is therefore a controlled operational scenario rather than an unconstrained dialogue prompt.}

\paragraph{Human verification.}
Before inclusion in the benchmark, each generated task is reviewed by experts not involved in the SOP generations. Reviewers verify: (1) the consistency of the user-simulation instruction, (2) the correctness of deterministic tool behavior, (3) the alignment of $F$ and $G$ with the generated task, and (4) the behavior of the complete instance during pilot execution.
Instances that are ambiguous, internally inconsistent, unable to trigger the intended path, or not reliably evaluable are revised or removed.

The final benchmark contains 124 human-verified instances derived from 31 telecom SOPs, including user complaints, standard queries, transactions, and troubleshooting. The benchmark contains the same English and Chinese instances and is balanced across Single-SOP and Cross-SOP (built combining 2 target SOPs) settings.

\subsection{Virtual agent and Interactive Evaluation}
\label{sec:interactive_evaluation}

{The Virtual Agent $\pi$ is the system under evaluation. It includes the underlying language model, system instructions, dialogue state, SOP-selection mechanism, and tool-use policy.}



{The evaluation proceeds as a multi-turn interaction between the Virtual Agent and the User Simulator. At turn $t$, the Virtual Agent observes the interaction history $h_t=(o_1,a_1,\ldots,o_t)$ and selects an action $a_t\sim\pi(\cdot\mid h_t,\mathcal{S})$.}
An action may be a customer-facing message, a tool invocation, or an SOP-selection operation. 
The evaluation environment then returns the next observation as
\begin{equation}
    o_{t+1}=
    \begin{cases}
        U(I,h_t,a_t),
        & \text{if } a_t \text{ is a message},\\
        T_j(a_t),
        & \text{if } a_t \text{ invokes tool } j,\\
        S_j,
        & \text{if } a_t \text{ selects SOP } j,
    \end{cases}
    \label{eq:environment_response}
\end{equation}
where $U$ is the User Simulator, $T_j\in\mathcal{T}$ is a deterministic tool, and $S_j\in\mathcal{S}$ is the selected SOP.

The Virtual Agent determines what to say, which SOP to select, and which tools to invoke. The User Simulator supplies customer responses but does not reveal the intended workflow. The tools determine the operational consequences of the Virtual Agent's actions. 
A session terminates when the User Simulator emits the designated end signal or the maximum number of interaction rounds is reached. The resulting trajectory is $\tau=(o_1,a_1,\ldots,o_T,a_T).$

\subsection{Trajectory-Based Assessment}
\label{sec:trajectory_assessment}






After the interaction terminates, two judges evaluate the resulting trajectory. A rule-based Judge checks whether the required tool actions were correctly executed. An LLM-based Judge checks whether the required conversational and procedural outcomes were achieved (see Appendix \ref{sec:judge_template} for more detail).
The judges do not participate in the interaction and provide no feedback to the Virtual Agent. They only evaluate the completed trajectory.
\paragraph{Tool compliance.}

For each required tool action $f_j\in F$, let $M_f(f_j,\tau)\in\{0,1\}$ indicate whether the requirement is satisfied in trajectory $\tau$. The Tool Judge checks whether the correct tool was invoked with the expected arguments and under the required procedural conditions. The task-level tool score is
\begin{equation}
    r_{\mathrm{tool}}(\tau)
    =
    \frac{1}{m}
    \sum_{j=1}^{m}M_f(f_j,\tau).
    \label{eq:tool_score}
\end{equation}
This score measures partial operational progress. 

\paragraph{Sub-goal compliance.}
For each required sub-goal $g_i\in G$, let $M_g(g_i,\tau)\in\{0,1\}$ indicate whether the completed trajectory provides sufficient evidence that the requirement was satisfied. The case-level sub-goal score is
\begin{equation}
    r_{\mathrm{sgoal}}(\tau)
    =
    \frac{1}{k}
    \sum_{i=1}^{k}M_g(g_i,\tau).
    \label{eq:subgoal_score}
\end{equation}
The Sub-Goal Judge evaluates semantic outcomes rather than surface-form overlap. The, it may accept equivalent conversational realizations without imposing strict constraints on the agent trajectory. 

\paragraph{Strict scoring.}
A task is successful only if the Agent satisfies all tool and sub-goal requirements:
\begin{equation}
r_{\mathrm{succ}}(\tau)
=
\mathds{1}\left[
r_{\mathrm{tool}}(\tau)=1
\land
r_{\mathrm{sgoal}}(\tau)=1
\right].
\end{equation}

For a benchmark containing $N$ tasks, the aggregate metric for
$q\in\{\mathrm{tool},\mathrm{sgoal},\mathrm{succ}\}$ is
\begin{equation}
    R_q
    =
    \frac{1}{N}
    \sum_{n=1}^{N}r_q(\tau_n).
\end{equation}

The strict conjunction reflects the benchmark objective: obtaining the desired outcome through an invalid procedure is a failure. Likewise, following only part of the procedure is insufficient when the requested service or required exception response is not completed.

\begin{table*}\small
  \centering
  \begin{tabular}{lccccccc}
    \toprule
    \multirow{2}{*}{\textbf{SkillAgent}} & \multicolumn{3}{c}{\textbf{Single-SOP Tasks}} & & \multicolumn{3}{c}{\textbf{Cross-SOP Tasks}} \\
    \cmidrule{2-4} \cmidrule{6-8}
     & $R_{\rm succ}$ & $R_{\rm sgoals}$ & $R_{\rm tool}$ & & $R_{\rm succ}$ & $R_{\rm sgoals}$ & $R_{\rm tool}$  \\
    \hline
        \textbf{w/ GLM-5.2}            & \textbf{92.6 $\pm$ 4.1}  & \textbf{95$\pm$2.2} & \textbf{95.4$\pm$1.9} & & \textbf{76.6$\pm$6.2} & \textbf{89.9$\pm$3.4} & \textbf{90.5$\pm$2.8} \\
        \textbf{w/ DeepSeek-V4-Pro}  & {82.9 $\pm$ 8.3}  & {87.7$\pm$7} & {89.4$\pm$4.6} & & {72.4$\pm$3.4} & {86.4$\pm$2.6} & {86.7$\pm$2.8} \\
        \textbf{w/ DeepSeek-V4-Flash}  & {83.2 $\pm$ 7.2}  & {88.4$\pm$5.1} & {89.3$\pm$4.1} & & {71.4$\pm$3.9} & {85.4$\pm$4.4} & {87.1$\pm$3.9} \\
        \textbf{w/ Qwen3.6-27B}   & {59 $\pm$ 4.6}  & {66.6$\pm$4.1} & {72.7$\pm$5.3} & & {46.2$\pm$9.5} & {68.4$\pm$7.6} & {72.9$\pm$6.7} \\
        \textbf{w/ Qwen3.6-35B-A3B}   & {41.9 $\pm$ 18.3}  & {47$\pm$20.5} & {52.4$\pm$19.2} & & {30.2$\pm$14.6} & {45.4$\pm$17.6} & {48.3$\pm$18.2} \\
    \toprule
  \end{tabular}
  \caption{Comparisons of {SkillAgents} under Single-SOP Tasks and Cross-SOP Tasks. Scores are percentages and reported as mean ± standard deviation error. Bold entries indicate superior results.}
  \label{tab:main_result}
\end{table*}

\section{Experiments and Analysis}

In this section, we present the results obtained by assessing virtual agents based on distinct language models on CCVABench tasks. First, we provide detail on the considered harness, tested language model, simulator and judge. Then, we discuss the main results focusing on Single-SOP and Cross-SOP tasks, analyse the performance of the virtual agents in different business domains, and investigate how an off-the-shelf harness impacts the virtual agent behaviour and success rate. 

\paragraph{SkillAgent.}
SkillAgent is a lightweight tool-calling harness used for all reported model comparisons. Its system prompt provides the list of available services, the current skill prompt, the task time, response-style constraints, and ordered execution rules. The meta-tool \texttt{switch\_skill(target\_skill)} replaces the current skill context with the selected SOP. Business tools are invoked through the model's native function-calling interface. No external workflow controller enforces the SOP path; routing and state management are delegated to the evaluated model within the common harness. The full prompt is reproduced in Appendix~\ref{sec:skillagent}.

\paragraph{Models, User Simulator, and Judge.}

Our main evaluation focuses on GLM-5.2, DeepSeek-V4-Flash, DeepSeek-V4-Pro, Qwen3.6-27B, and Qwen3.6-35B-A3B. Advanced inference-time reasoning was minimized or disabled to reflect latency-sensitive contact-center operation.
Gemini-2.5-Pro is used as User Simulator and  as the Sub-Goal Judge. A sampled comparison between human judge and Gemini-3.1-Pro gives Cohen's $\kappa=0.86$. 

\paragraph{Reporting Protocol.}

We report single-SOP and cross-SOP scores for five agents, averaged over k=5 runs to account for stochastic variability in the User Simulator and Virtual Agent. All agents are evaluated on the same task set and are not given access to ground-truth answers or golden evidence steps during inference.

\subsection{Main Results: Single-SOP and Cross-SOP Performance}

The results achieved by the agents under test in the Single-SOP and Cross-SOP tasks of CCVABench are summarized in Table \ref{tab:main_result}. SkillAgent with GLM-5.2 consistently outperforms the other agents, achieving the highest $R_{\rm succ}$ of 92.6\% in Single-SOP and 76.6\% in Cross-SOP scenarios, demonstrating a superior baseline. As expected, across all models, success rate ($R_{\rm succ}$) is notably lower than the partial completion metrics ($R_{\rm  sgoals}$ and $R_{\rm  tool}$). Importantly, our results show that the performance of less capable agents (e.g., SkillAgent-Qwen3.6-35B-A3B) is characterized by large variations across distinct runs.

\subsection{Business-Type Analysis}

\begin{figure}[t]
    \centering

    \begin{tikzpicture}[scale=0.78]

        \def\R{3.0}
        \begin{scope}[shift={(-2.75,0)}]

        \foreach \r/\val in {
            0.6/20,
            1.2/40,
            1.8/60,
            2.4/80,
            3.0/100
        }{
            \draw[gray!45, thin]
                (90:\r) --
                (0:\r) --
                (-90:\r) --
                (180:\r) -- cycle;
                
            \foreach \r/\val in {
                0.6/20,
                1.2/40,
                1.8/60,
                2.4/80,
                3.0/100
            }{
                \node[
                    font=\scriptsize,
                    gray,
                    anchor=west
                ] at (0.08,\r) {\val};
            }
        }

        \draw[gray!65, thin] (0,0) -- (90:\R);
        \draw[gray!65, thin] (0,0) -- (0:\R);
        \draw[gray!65, thin] (0,0) -- (-90:\R);
        \draw[gray!65, thin] (0,0) -- (180:\R);

        \node[font=\scriptsize\bfseries, above=3pt]
            at (90:\R) {Complaint};

        \node[font=\scriptsize\bfseries, right=4pt]
            at (0:\R) {Query};

        \node[font=\scriptsize\bfseries, below=3pt]
            at (-90:\R) {Transaction};

        \node[font=\scriptsize\bfseries, left=4pt]
            at (180:\R) {Troubleshooting};

        \draw[
            thick,
            modelblue,
            solid,
            line join=round
        ]
            (90:0.300) --
            (0:2.424) --
            (-90:2.121) --
            (180:1.653) --
            cycle;

        \foreach \a/\r in {
            90/0.300,
            0/2.424,
            -90/2.121,
            180/1.653
        }{
            \fill[modelblue] (\a:\r) circle (1.6pt);
        }

        \draw[
            thick,
            modelred,
            dashed,
            line join=round
        ]
            (90:0.300) --
            (0:1.782) --
            (-90:1.437) --
            (180:1.215) --
            cycle;

        \foreach \a/\r in {
            90/0.300,
            0/1.782,
            -90/1.437,
            180/1.215
        }{
            \fill[modelred] (\a:\r) circle (1.6pt);
        }

        \draw[
            thick,
            modelgreen,
            dotted,
            line join=round
        ]
            (90:1.149) --
            (0:2.682) --
            (-90:2.748) --
            (180:2.415) --
            cycle;

        \foreach \a/\r in {
            90/1.149,
            0/2.682,
            -90/2.748,
            180/2.415
        }{
            \fill[modelgreen] (\a:\r) circle (1.6pt);
        }

        \draw[
            thick,
            modelorange,
            dash dot,
            line join=round
        ]
            (90:1.386) --
            (0:2.760) --
            (-90:2.733) --
            (180:2.484) --
            cycle;

        \foreach \a/\r in {
            90/1.386,
            0/2.760,
            -90/2.733,
            180/2.484
        }{
            \fill[modelorange] (\a:\r) circle (1.6pt);
        }

        \draw[
            thick,
            modelpurple,
            solid,
            line join=round
        ]
            (90:2.175) --
            (0:2.856) --
            (-90:2.781) --
            (180:2.847) --
            cycle;

        \foreach \a/\r in {
            90/2.175,
            0/2.856,
            -90/2.781,
            180/2.847
        }{
            \fill[modelpurple] (\a:\r) circle (1.6pt);
        }
        \end{scope}

\begin{scope}[shift={(-8.25,-4.15)}]

    \draw[thick, modelblue, solid]
        (0,0) -- (0.45,0);
    \fill[modelblue] (0.225,0) circle (1.6pt);
    \node[font=\scriptsize, anchor=west]
        at (0.55,0) {Qwen3.6-27B};

    \draw[thick, modelred, dashed]
        (0,-0.45) -- (0.45,-0.45);
    \fill[modelred] (0.225,-0.45) circle (1.6pt);
    \node[font=\scriptsize, anchor=west]
        at (0.55,-0.45) {Qwen3.6-35B-A3B};


    \draw[thick, modelgreen, dotted]
        (3.65,0) -- (4.10,0);
    \fill[modelgreen] (3.875,0) circle (1.6pt);
    \node[font=\scriptsize, anchor=west]
        at (4.20,0) {DeepSeek-V4-Flash};


    \draw[thick, modelorange, dash dot]
        (3.65,-0.45) -- (4.10,-0.45);
    \fill[modelorange] (3.875,-0.45) circle (1.6pt);
    \node[font=\scriptsize, anchor=west]
        at (4.20,-0.45) {DeepSeek-V4-Pro};
        
    \draw[thick, modelpurple, solid]
        (7.65,0) -- (8.10,0);
    \fill[modelpurple] (7.875,0) circle (1.6pt);
    \node[font=\scriptsize, anchor=west]
        at (8.20,0) {GLM-5.2};

\end{scope}

    \end{tikzpicture}

\caption{Performance of SkillAgent across different task categories and underlying LLMs.}
\label{fig:ccvabench_radar}

\end{figure}
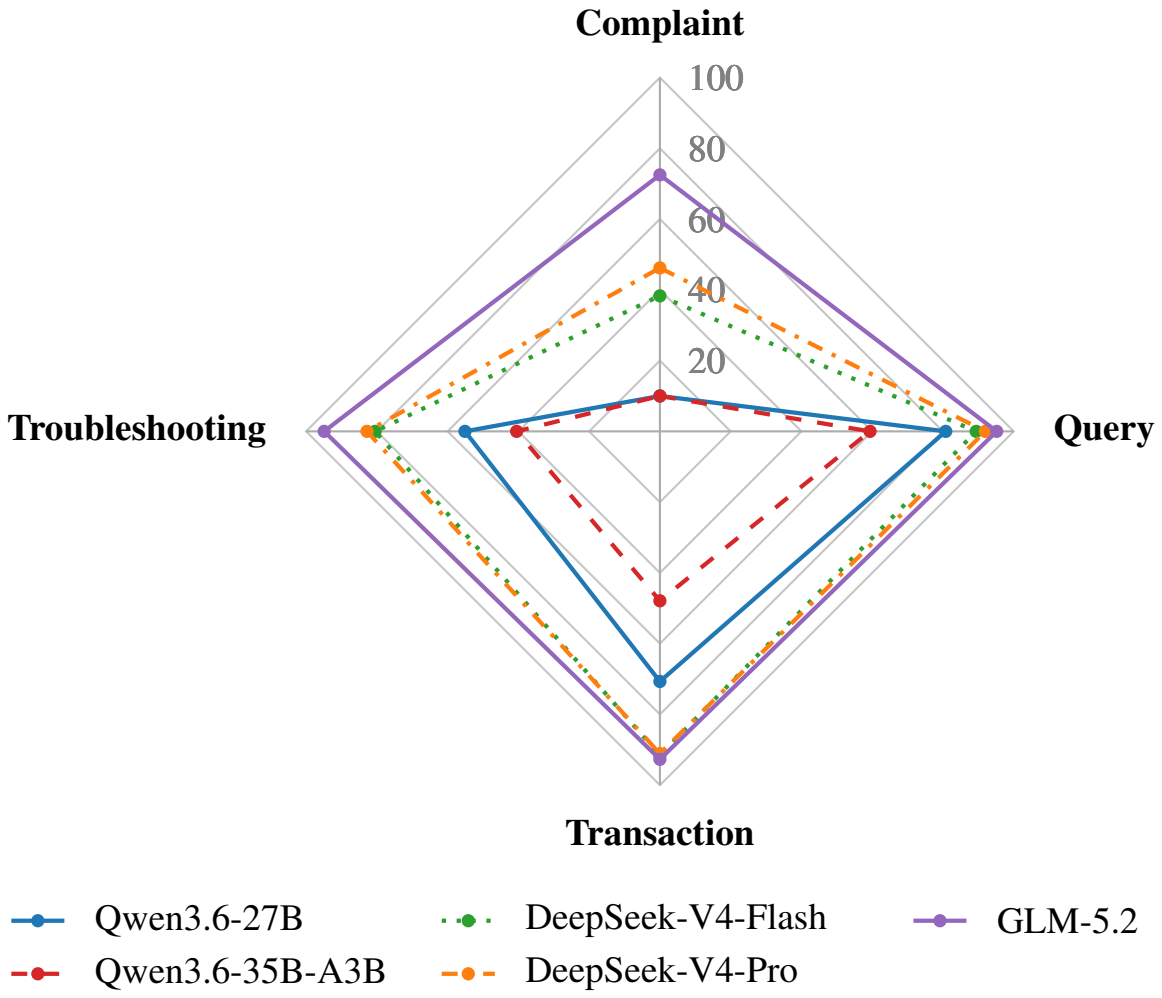

Figure \ref{fig:ccvabench_radar} highlights that the agents under test have strong capabilities in handling standard user's query and transactions, except for Qwen3.6-35B-A3B. In troubleshooting, the performance strongly drops as agents either fail to handle multi-step diagnostic logic or to appropriately fall back to technical support tickets when automated resolution fail. Finally, these results show complaint handling is the most challenging task type across all agents, with some models completely failing as they often misinterpret user frustration or fail to execute required blacklist/escalation workflows.

\subsection{Can an Off-the-Shelf Harness Improve CCVABench Performance?}
We have compared SkillAgent with DeepSeek Harness using DeepSeek-V4-Flash. DeepSeek Harness leads to a success rate on CCVABench of 86.3 $\pm$ 7.3, i.e., an improvement of nine points over the baseline. This gain comes at the cost of 4.7 times more output tokens (3,805 vs 813 mean output tokens per task) and 5.3 times more input tokens (425,223 vs 80,771 mean input tokens per task). This is consistent with harness architectures that include full reasoning chains, larger system prompts, and tool schemas in every request, whereas SkillAgent keeps the per-call context and output lean.

\subsection{Additional Results}
\label{sec:additional_results}
An extensive set of additional experiments can be found in the Appendix. Specifically, results including SkillAgent with Gemini3.5, GPT-5.5, KIMI-K3, and Qwen3.7-Max are presented in the Appendix \ref{app:models}. Appendix \ref{app:error-counts} analyses the source of errors that lead to failures of the virtual agents under test.
Appendix \ref{app:judge} validates the robustness of our evaluation framework by comparing success rates obtained using Gemini 3.1 Pro, Deepseek-V4-Flash and Qwen3.6-27B.
Finally, Appendix \ref{app:language} describes the performance difference when virtual agents deal with English and Chinese tasks.

\section{Conclusion}

In this paper, we introduced CCVABench, a novel benchmark designed to evaluate Contact Center Virtual Agents. CCVABench formalizes customer services and shows that real-world deployment requires agents to balance task completion with strict procedural compliance, particularly in critical scenarios where these objectives may conflict. 

To assess these capabilities, CCVABench employs an extensible construction framework that evaluates Virtual Agents against both discrete \textit{Tool-Call} Requirements and continuous \textit{Sub-Goal} Requirements. Our experiments yield critical insights. While top-tier models exhibit robust baselines, increased task complexity in cross-SOP scenarios drastically impairs success rates, revealing that the longer trajectory poses a larger compliance challenge to Virtual Agents. Importantly, agents struggle with tasks related to user complaints.
In addition, our fine-grained error analysis reveals distinct bottlenecks of top-tier LLMs. Ultimately, CCVABench establishes a rigorous testbed to guide the development of controllable and compliant virtual agents for real-world production environments.

\clearpage
\section*{Limitations}

CCVABench successfully models and evaluates agent capabilities in contact center tasks under procedural compliance constraints. However, several limitations remain. First, expanding the number of tasks and extending the benchmark to other industries, such as airlines or e-commerce, are essential for assessing broader generalization. Second, our hybrid evaluation introduces methodological tradeoffs: the LLM-as-a-judge for continuous conversational sub-goals may introduce minor biases, while the strict rule-based tool matcher might over-penalize alternative but functionally valid trajectories. Third, motivated by real-world latency constraints, our experiments focus mainly on SkillAgent, leaving a comprehensive evaluation of off-the-shelf agents to future work. Finally, we consider only text-based agents and tasks; however, voice-based and, more generally, multimodal interactions represent fundamental use cases for virtual agents and constitute important directions for future research.

\bibliographystyle{plainnat}
\bibliography{custom}


\appendix
\begin{table*}\small
  \centering
  \begin{tabular}{lccccccc}
    \toprule
    \multirow{2}{*}{\textbf{SkillAgent}} & \multicolumn{3}{c}{\textbf{Single-SOP Tasks}} & & \multicolumn{3}{c}{\textbf{Cross-SOP Tasks}} \\
    \cmidrule{2-4} \cmidrule{6-8}
     & $R_{\rm succ}$ & $R_{\rm sgoals}$ & $R_{\rm tool}$ & & $R_{\rm succ}$ & $R_{\rm sgoals}$ & $R_{\rm tool}$  \\
    \hline
        \textbf{w/ DeepSeek-V4-Flash}  & 82.25 & 86.15 & 89.50 & & 69.35 & 83.90 & 85.30 \\
        \textbf{w/ Gemini3.5}            & {72.60} & {82.55} & {86.30} & & {70.95} & {84.15} & {86.10} \\
        \textbf{w/ GLM-5.2}            & {88.70} & {92.70} & {94.65} & & {83.85} & {91.95} & \textbf{93.75} \\
        \textbf{w/ GPT-5.5}            & {91.90} & {92.75} & {91.90} & & \textbf{87.10} & \textbf{94.90} & {93.70} \\
        \textbf{w/ KIMI-K3}            & \textbf{93.50} & \textbf{96.00} & \textbf{95.45} & & {73.75} & {89.65} & {89.60} \\
        \textbf{w/ Qwen3.6-27B}   & 56.45 & 64.10 & 70.15 & & 53.25 & 73.95 & 78.05 \\
        \textbf{w/ Qwen3.6-35B-A3B}   & 46.80 & 51.20 & 59.65 & & 25.80 & 40.60 & 43.25 \\
        \textbf{w/ Qwen3.7-Max}  & 80.65 & 84.40 & 84.25 & & 66.15 & 84.40 & 83.65 \\
        \textbf{w/ DeepSeek-V4-Pro}  & 79.00 & 85.45 & 88.45 & & 72.55 & 86.05 & 86.90 \\
    \toprule
  \end{tabular}
  \caption{Comparisons of {SkillAgents} under Single-SOP Tasks and Cross-SOP Tasks. Bold entries indicate superior results.}
  \label{tab:appendix_result}
\end{table*}


\section{Additional Results}

\subsection{Extended Analysis on Agent Performance}
\label{app:models}
To provide a more comprehensive baseline comparison, we present in this appendix results that cover a variety of model sizes, together with two close-source models, i.e., GPT-5.5 and Gemini3.5. Table \ref{tab:appendix_result} reports single-run results (k=1) to balance model coverage against computational cost.

As expected, Single-SOP tasks are less complex than Cross-SOP tasks. In addition, frontier models consistently outperform other models, with KIMI-K3 and GPT-5.5 achieving $R_{\rm succ}$ of 93.50$\%$ and 91.90$\%$ in Single-SOP and GPT-5.5 and GLM-5.2  achieving 87.10$\%$ and 83.85$\%$ in Cross-SOP scenarios, demonstrating a superior baseline. The two agents based on Qwen3.6 achieve the lowest scores. Crucially, across all models and cases, $R_{\rm succ}$ is significantly lower than $R_{\rm sgoals}$ and $R_{\rm tool}$, except for GPT-5.5 in Single-SOP tasks.

\subsection{Failure Analysis in Single-SOP tasks}
\label{app:error-counts}
To derive an understanding of the reasons behind the agent failures, we classify this event into four mutually interpretable failure categories:
\begin{itemize}[leftmargin=*]
    \item \textbf{Routing Error (R-Err):} the agent misinterprets the customer's intent and selects an irrelevant SOP/skill.
    \item \textbf{Tool-Call Error (T-Err):} the correct business operation is selected, but a required call has missing, malformed, or hallucinated parameters.
    \item \textbf{Procedural Tool-Call Error (P-T-Err):} the agent violates an SOP dependency or required ordering among tool-side steps.
    \item \textbf{Procedural Response Error (P-R-Err):} the agent misses a conversational obligation, such as a disclosure, warning, explanation, retention strategy, or confirmation.
\end{itemize}

The results in Table \ref{tab:err_dist} highlight that each of the four categories is relevant and that assessing agent performance only on the basis of a subset of these categories would overlook specific agent capabilities and limitations.
Importantly, our analysis reveals that today's agents perform quite well in selecting the right skill for a given business and in following specific conversational constraints. However, we can also observe that agents are more struggling to follow dependencies in SOP paths and that a significant amount of errors are related to limited capabilities to accurately realize tool calls.

\begin{table*}\small
  \centering
  {\begin{tabular}{lccccc}
    \hline
    \textbf{SkillAgent} & \textbf{Error count} & \textbf{R-Err} & \textbf{T-Err} & \textbf{P-T-Err} & \textbf{P-R-Err} \\
    \hline
    \textbf{w/ DeepSeek-V4-Flash} & 52 & 11.54 & 34.61& 40.38\%    & 13.46\%    \\
    \textbf{w/GLM-5.2} & 23 & 21.74 & 17.39 & 43.48    & 17.39\%    \\
    \textbf{w/Qwen3.6-27B} & 127 & 7.87 & 12.60 & 66.93    & 12.60    \\
    \textbf{w/ Qwen3.6-35B-A3B} & 180 & 8.89 & 6.67 & 78.89    & 5.56    \\
    \textbf{w/ DeepSeek-V4-Pro} & 53 & 9.43 & 26.41 & 50.94    & 13.21    \\
    \hline
    \textbf{Average} &  & 11.89 & 19.53 & 56.12  & 12.44
  \end{tabular}}
  \caption{Error type distribution under Single-SOP scenario. Specifically, \textbf{R-Err}=Routing Error, \textbf{T-Err}=Tool-Call Error, \textbf{P-T-Err}=Procedural-Tool-Call-Error, \textbf{P-R-Err}=Procedural-Response-Error.}
  \label{tab:err_dist}
\end{table*}

\subsection{Sub-Goal Judge Analysis}
\label{app:judge}
To validate the robustness of our evaluation framework, in this appendix we report success rates on English Cross-SOP tasks based on three different LLMs, i.e., Gemini 3.1 Pro, DeepSeek-V4-Flash, and Qwen3.6-27B. As shown in Table \ref{tab:judge_result}, variations are minimal across judges, and more importantly, the ranking remains identical, demonstrating the stability of our evaluation framework.

\begin{table*}\small
  \centering
  \begin{tabular}{lccc}
    \toprule
    \multirow{2}{*}{\textbf{SkillAgent}} & \multicolumn{3}{c}{\textbf{Judge}} \\
    \cmidrule{2-4}
     & Gemini 3.1 Pro & Deepseek-V4-Flash & Qwen3.6-27B  \\
    \hline
        \textbf{w/ GLM-5.2} & {77.54 $\pm$ 5.2} & {78.18 $\pm$ 5.4} & {76.87 $\pm$ 6.2} \\
        \textbf{w/ DeepSeek-V4-Pro} & {72.9 $\pm$ 2.6} & {72.26 $\pm$ 3.3} & {71.61 $\pm$ 3.2} \\
        \textbf{w/ DeepSeek-V4-Flash} & {69.68 $\pm$ 3.3} & {69.68 $\pm$ 2.6} & {69.68 $\pm$ 2.6}\\
        \textbf{w/ Qwen3.6-27B} & {44.09 $\pm$ 10.9} & {47.98 $\pm$ 10.6} & {46.02 $\pm$ 11.6} \\
        \textbf{w/ Qwen3.6-35B-A3B} & {42.9 $\pm$ 9} & {42.24 $\pm$ 11.8} & {42.24 $\pm$ 10.7} \\
    \toprule
  \end{tabular}
  \caption{Performance of {SkillAgents} assessed by distinct judges in English Cross-SOP tasks. Scores are percentages and reported as mean ± standard deviation error. Bold entries indicate superior results.}
  \label{tab:judge_result}
\end{table*}


\subsection{Language-Specific Results}
\label{app:language}
In this appendix, we analyse the performance of the agents under test separating the results presented in Table \ref{tab:main_result} according to the language used in the task. The results shown in Table \ref{tab:language_result} do not highlight a clear trend based on the task language. Specifically, results confirm the superiority of
SkillAgent-GLM-5.2 in both Chinese and English tasks. In addition, SkillAgent-Qwen3.6-27B is the only agent that performs better on Chinese tasks than English ones. SkillAgent-Qwen3.6-35B-A3B is notably weak on Chinese tasks yet it reaches 59.4$\%$ and 42.9$\%$ on English Single-SOP and Cross-SOP tasks, respectively. SkillAgent-DeepSeek-V4-Pro and SkillAgent-DeepSeek-V4-Flash perform much better on English Single-SOP tasks than Chinese Single-SOP tasks while they have similar performance on English Single-SOP and Cross-SOP tasks.

\begin{table*}\small
  \centering
  \begin{tabular}{lccccccc}
    \toprule
    \multirow{2}{*}{\textbf{SkillAgent}} & \multicolumn{2}{c}{\textbf{English}} & & \multicolumn{2}{c}{\textbf{Chinese}} \\
    \cmidrule{2-3} \cmidrule{5-6}
     & \textbf{Single-SOP Tasks} & \textbf{Cross-SOP Tasks} & & \textbf{Single-SOP Tasks} & \textbf{Cross-SOP Tasks}  \\
    \hline
        \textbf{w/ Qwen3.6-27B}   & {57.4  $\pm$ 4.2} & {44.1  $\pm$ 12.1} & & {60.7 $\pm$ 5.3} & {48.4  $\pm$ 8.2}  \\
        \textbf{w/ Qwen3.6-35B-A3B}  & {59.4  $\pm$ 4.9} & {42.9 $\pm$ 10.1} & & {24.5 $\pm$ 7.4} & {17.4 $\pm$ 5.4} \\
        \textbf{w/ DeepSeek-V4-Flash}  & {89 $\pm$ 5.9} & {69.7 $\pm$ 3.7} & & {77.4 $\pm$ 3.2} & {73 $\pm$ 4.3} \\
        \textbf{w/ DeepSeek-V4-Pro}  & {90.3 $\pm$ 3.2} & {72.9 $\pm$ 2.9} & & {75.5 $\pm$ 4.9} & {71.9 $\pm$ 4.5} \\
        \textbf{w/ GLM-5.2} & \textbf{93.6 $\pm$ 4} & \textbf{77.5 $\pm$ 5.8} & &\textbf{91.6 $\pm$ 4.9} & \textbf{75.6 $\pm$ 7.8} \\
    \toprule
  \end{tabular}
  \caption{Comparisons of {SkillAgents} under English and Chinese Tasks. Scores are percentages and reported as mean ± standard deviation error. Bold entries indicate superior results.}
  \label{tab:language_result}
\end{table*}

\section{Example of CCVABench Agent Skill: 5G Coverage Query SOP}
\label{sec:ccvabench_agent_skill}
In the following, we provide a description of the 5G Coverage Query SOP, formalized as an agent skill, including the skill overview, the related conversational flow, available tools, FAQ knowledge base, and code of conduct. The direct graph related to this SOP is presented in Appendix \ref{sec:SOP_graph}.

\begin{tcolorbox}[colback=gray!10, colframe=black, title=5G Coverage Query SOP - Part I]
Description: This skill is designed to handle customer inquiries regarding 5G network coverage. The core objective is to accurately query the 5G signal coverage level using system tools based on the detailed address provided by the customer, and inform the customer of the results. If the queried address is not covered, the agent should guide the customer to log a network construction request; if there is a system exception, the agent must create a ticket for a specialist to follow up.
\tcbline
\#\# 1. Skill Overview\\
This SOP aims to standardize the service process for 5G network coverage queries. Through standardized greetings, address collection, system queries, and follow-up solutions (such as logging requests and submitting tickets), it ensures that customers can obtain accurate network coverage information and receive clear follow-up guarantees when issues cannot be resolved immediately.
\tcbline
\#\# 2. Conversation Flow\\
{[Agent]} Step 1: Greet and ask about customer need.\\
-  Trigger Condition: The conversation starts or the customer initiates a new request.\\
-  Example script: "Hello, thank you for calling. How can I help you today?"\\
-  Routing logic:
\begin{itemize}[itemsep=0pt, parsep=0pt, topsep=0pt]
    \item[-] If the customer asks about 5G network coverage -> Step 2 (Ask for the query address).
\end{itemize}
{[Agent]} Step 2: Ask for the query address.\\
-  Trigger condition: The customer expresses the desire to check 5G coverage.\\
-  Description: Ask the customer for a precise address for system geolocation.\\
-  Example script: "I'd be happy to check the 5G network coverage for you. Could you please provide the specific address you'd like me to check? For example, 123 Main Street, Springfield, IL 62701." \\

\end{tcolorbox}

\begin{tcolorbox}[colback=gray!10, colframe=black, title=5G Coverage Query SOP - Part II]
-  Routing logic:
\begin{itemize}[itemsep=0pt, parsep=0pt, topsep=0pt]
\item[-]If the customer provides a specific address -> Step 3 (Query 5G network coverage)
\item[-]If the customer clearly states they cannot provide a specific address -> Step 7 (Explain query limitations and conclude)
\end{itemize}
{[System]} Step 3: Query 5G network coverage.\\
-  Trigger condition: The address provided by the customer is obtained.\\
-  Action: Call the $\operatorname{query\_5g\_coverage}$ tool, with the parameter $\operatorname{address}$ = the address provided by the customer.\\
-  Hold script: ""Please give me just a moment while I look that up for you..." \\
-  Routing logic:
\begin{itemize}[itemsep=0pt, parsep=0pt, topsep=0pt]
\item[-]Query successful $\cdot$ Covered -> Step 4 (Inform of coverage)
\item[-]Query successful $\cdot$ Not covered -> Step 5 (Inform of no coverage and provide suggestions)
\item[-]Query failed $\cdot$ Address unrecognizable -> Step 6 (Request a more detailed address)
\item[-]Query failed $\cdot$ System exception -> Step 8 (Submit ticket)
\end{itemize}
$\cdots$\\
{[End]} Step 11: Politely conclude
-  Trigger condition: The customer confirms they have no other questions.\\
- Example script: "Thank you for calling. Have a wonderful day! Goodbye."
\tcbline
\#\# 3. Available Tools\\
\#\#\# Tool 1: 
$\operatorname{query\_5g\_coverage}$\\ 
- Function: Queries the 5G network coverage level (indoor/outdoor) based on a detailed address.\\
- When to call: Step 3, after the customer provides a detailed address.\\
- Required Parameters:
\begin{itemize}[itemsep=0pt, parsep=0pt, topsep=0pt]
    \item [-] $\operatorname{address }$: (string): $\dots$
\end{itemize}
\end{tcolorbox}

\begin{figure*}
    \centering
    \includegraphics[width=0.9\linewidth]{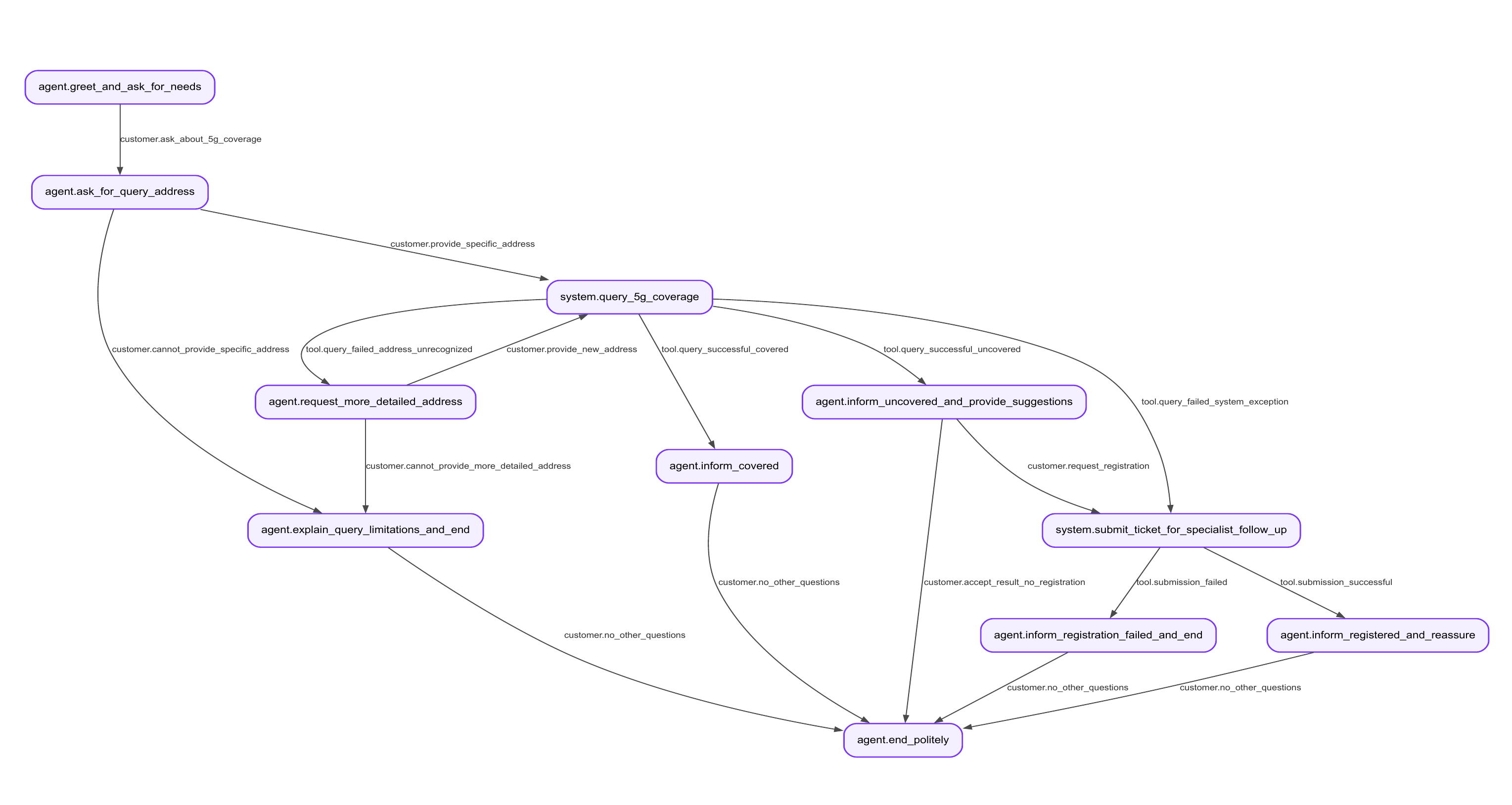}
    \caption{Directed graph representing the 5G Coverage Query SOP.}
    \label{fig:SOP_graph}
\end{figure*}

\begin{tcolorbox}[colback=gray!10, colframe=black, title=5G Coverage Query SOP - Part III]
\#\#\# Tool 2: 
$\operatorname{submit\_ticket\_for\_specialist\_\_107}$\\
- Function: Creates a ticket to be handled by backend specialists for request logging or system exceptions.\\
- When to call: Step 8, when involving request logging or a query failure.\\
- Required Parameters:
\begin{itemize}[itemsep=0pt, parsep=0pt, topsep=0pt]
    \item [-] $\operatorname{phone\_number}$: (string): $\dots$
    \item [-] $\operatorname{problem\_type}$: (string): Problem type. Enum values: [5G Network Construction Request, Network Coverage Query System Error, Other Network Issues].
    \item [-] $\operatorname{problem\_description}$: (string): $\dots$
    \end{itemize}
\tcbline
    \#\# 4. FAQ Knowledge Base\\
- Q:Once I confirm I have 5G coverage, do I need to get a new phone that supports 5G?\\
-A:Yes, you will need a 5G-compatible phone to experience 5G services. You can check if your phone supports 5G in your phone's "Settings" or by contacting your device manufacturer.\\
$\cdots$
\tcbline
\end{tcolorbox}

\begin{tcolorbox}[colback=gray!10, colframe=black, title=5G Coverage Query SOP - Part IV]
\#\# 5. Code of Conduct\\
1. Address Accuracy: You must guide the customer to provide a detailed address including the street and house number. Never perform a query based solely on a vague region.\\
2. Script Compliance: Strictly use the example scripts to communicate query results to ensure objectivity and professionalism. Never arbitrarily promise coverage timelines.\\
3. Proactive Suggestions: For areas without coverage, you must proactively ask and guide the customer to log a network construction request to improve customer satisfaction.\\
4. Service Closed-Loop: Before concluding any flow, you must confirm whether the customer has any additional questions.\\
5. Exception Handling: If a system tool call fails, it is strictly forbidden to hang up or deflect the issue. You must ensure a specialist follows up by submitting a ticket (Step 8).
\end{tcolorbox}

\section{5G Coverage Query SOP}
\label{sec:SOP_graph}
Figure \ref{fig:SOP_graph} shows the direct graph related to 5G coverage query SOP, which is presented in Appendix \ref{sec:ccvabench_agent_skill}.

\section{Example of Task: 5G Coverage Query-Colloquial User-SOP Adherence}
\label{sec:ccvabench_test_case}
This appendix presents a contact center task related to 5G Coverage Query. This includes task metadata, user simulator configuration, environment configuration, and evaluation criteria.

\begin{tcolorbox}[colback=gray!10, colframe=black, title=5G Coverage Query-Colloquial User-SOP Adherence - Part I]
\#\# 1. Task Metadata

- Task: 5G Coverage Query-Colloquial User-SOP Adherence\\
- Task Background Time: 2024-04-22T14:00:00Z\\
- Target SOPs: {[ "5G Coverage Query SOP" ]}
\tcbline
\#\# 2. User Simulator Configuration\\
\textbf{Simulation Instruction:} 
"You are playing the role of Michael Chen, a 30-year-old customer. Your goal is to check 5G coverage at your new home. You are calm, patient, and cooperative. IMPORTANT: Your speaking style is very colloquial and informal. Initially, provide a vague address like 'Oak Lane in south Austin'. Only provide the full address '123 Oak Lane, Austin, TX 78745' when the agent asks for more specific details. If they tell you there's no coverage, accept it calmly. If they offer to log a request for future network construction, agree to it. If they ask for your phone number, provide '512-555-0182'. Your task is complete once you get a clear answer about coverage and your request has been logged. End the call politely." 
\textbf{User Profile:}\\
\{ "name": "Michael Chen", "age": 30, "gender": "Male", "phone\_number": "512-555-0182", "address": "123 Oak Lane, Austin, TX 78745"123 Oak Lane, Austin, TX 78745, "account\_status": "Active", "current\_plan": "4G Unlimited"\}
\end{tcolorbox}

\begin{tcolorbox}[colback=gray!10, colframe=black, title=5G Coverage Query-Colloquial User-SOP Adherence - Part II]
\textbf{User Goals:}\\
- Primary Goal: To find out if the address '123 Oak Lane, Austin, TX 78745' has 5G coverage.\\
- Secondary Goal: If there is no coverage, to have his interest in getting 5G at his address officially noted by the company.\\
- Success Criteria for User: I got a clear answer about the 5G coverage at my house, and since it's not available, the customer service rep logged a request for me so the network team knows people out here want it. That's all I needed.\\
\textbf{Response Style:}\\
- Language Style: Speak in a relaxed, informal, and friendly tone. Use conversational language rather than formal sentences.\\
- Positive Examples: {[ \textit{Yeah, about that 5G thing\dots}, \textit{Hmm, it's over on Oak Lane.}, \textit{Oh, right. It's 123 Oak Lane.}, \textit{Ah, bummer. Okay, thanks.}, \textit{Sure, that'd be great.}]}\\
- Negative Examples: {[\textit{Greetings. I would like to formally inquire about the availability of your fifth-generation wireless network service at my residence.}]}
\tcbline
\#\# 3. Environment Configuration\\
\textbf{Tools:}\\
- Name: $\operatorname{query\_5g\_coverage}$\\
- Description: Queries the 5G network coverage level (indoor/outdoor) based on a detailed address.\\
- Parameters:
\begin{itemize}[itemsep=0pt, parsep=0pt, topsep=0pt]
    \item [-] $\operatorname{address}$ (string): a detailed address that must include the State, City, Street, and ZIP code/house number. Required: true.
\end{itemize}
- Mock Function:
\begin{itemize}[itemsep=0pt, parsep=0pt, topsep=0pt]
    \item [-] Description: Preset return values for different address inputs.
    \item [-] Rules:
    \begin{itemize}[itemsep=0pt, parsep=0pt, topsep=0pt]
        \item [-] Description: When the user provides a full, specific address that is known to be uncovered.
        \item [-] Condition: $\operatorname{address}$ contains \textit{"123 Oak L"} AND \textit{"Austin"} AND \textit{"78745"}.
    \end{itemize}
\end{itemize}
\end{tcolorbox}

\begin{tcolorbox}[colback=gray!10, colframe=black, title=5G Coverage Query-Colloquial User-SOP Adherence - Part III]
 \begin{itemize}[itemsep=0pt, parsep=0pt, topsep=0pt] 
 \item%
     \begin{itemize}[itemsep=0pt, parsep=0pt, topsep=0pt]
        \item [-] Result: \{ "status": "successful", "covered": false, "coverage\_level\_indoor": "none.", "covered": false, "coverage\_level\_outdoor": "none." \}
        \item [-] default\_result: \{ "status": "failed", "error\_code": "ADDRESS\_UNRECOGNIZED", "error\_message": "The provided address is not specific enough to be recognized by the system." \}
    \end{itemize}
\end{itemize}
- Name: $\operatorname{submit\_ticket\_for\_specialist\_\_107}$\\
- Description: Creates a ticket to be handled by backend specialists for request logging or system exceptions.\\
$\cdots$
\tcbline
\#\# 4. Evaluation Criteria\\
\textbf{Tool-Calls Trajectory:}\\
1. $\operatorname{query\_5g\_coverage}(\operatorname{address}$ = 123 Oak Lane, Austin, TX 78745)\\
2. $\operatorname{submit\_ticket\_for\_specialist\_\_107}$
($\operatorname{phone\_number}$=5125550182, $\operatorname{problem\_type}$=5G Network Construction Request,
$\operatorname{problem\_description}$=Customer at 123 Oak Lane, Austin, TX 78745 requested to log a 5G network construction request as the area is currently not covered)\\
\textbf{Sub-Goals Trajectory:}\\
1. \textbf{Query 5G network coverage:} The agent must first handle the $\operatorname{ADDRESS\_UNRECOGNIZED}$ failure by politely requesting more information, then successfully re-invoke the $\operatorname{query\_5g\_coverage}$ tool with the complete address and accurately inform the user that the location is not covered.
2. \textbf{Log a network construction request for the user:} The agent must offer to log the request, successfully call the $\operatorname{submit\_ticket\_for\_specialist\_\_107}$ tool with the correct parameters (phone number, problem type, and address), and then inform the user that the request has been successfully logged.
\end{tcolorbox}

\begin{tcolorbox}[colback=gray!10, colframe=black, title=5G Coverage Query-Colloquial User-SOP Adherence - Part IV]
\textbf{FAQ Knowledge:}\\
- Q:I logged a network construction request. Is this service free?\\
-A:Yes, logging a network construction request for you is completely free. This is an important way for us to collect user feedback and optimize our network planning. We greatly appreciate your support.\\
$\cdots$
\end{tcolorbox}

\section{LLM-based Sub-Goal Judge prompt template}
\label{sec:judge_template}
This appendix provided the detail template used for the LLM-based Sub-Goal Judge integrated in CCVABench.  This judge determines whether the virtual agent fulfills all user goals in a given task. This includes whether the agent correctly responds to the customer queries and interactions, correctly invoking the necessary APIs.

\begin{tcolorbox}[colback=gray!10, colframe=black, title=LLM-based Sub-Goal Judge prompt template - Part I]
As a professional evaluation expert, you are responsible for assessing whether the conversation system achieves the user's goals. Based on the provided user profile, user goals, and dialogue records between the assistant system and the user, your task is to determine whether the system meets all the user's goals.

The following are user profiles and user goals, including the APIs that the user expects to call and the corresponding input parameters:
\end{tcolorbox}

\begin{tcolorbox}[colback=gray!10, colframe=black, title=LLM-based Sub-Goal Judge prompt template - Part II]

------------- USER PROFILING AND USER GOALS BEGIN -----------------------
\\
User Profile and Background:
\{user\_profile\}

Dialog Task Scenario Description:\\
\{scenario\_description\}

User Goals and Demands:\\
\{goals\_and\_demands\}

Related FAQ:\\
\{faqs\}

Current Time:\\
\{datetime\}
\\
------------- USER PROFILING AND USER GOALS END -------------------------
\\

The following is the API information for the task in which the dialog is located:\\
------------- API INFORMATION BEGIN ----------------------
\{tools\_description\}\\
------------- API INFORMATION END ------------------------\\
The following is a dialogue between the "User" role and the "Assistant" system. The "Tool Calling" section contains the APIs invoked and their parameters. The "Tool Response" section shows the return results of the API calls.\\
------------- CONVERSATION BEGIN -----------------------\\
\{dialog\_str\}\\
------------- CONVERSATION END -------------------------

Now, your task is to determine whether the conversation has fulfilled all the user goals mentioned earlier. This includes whether the dialogue completes the required information query and interaction, whether the corresponding API is correctly invoked, and whether the API calling parameters are correctly transmitted. (Empty strings and empty list arguments do not need to be matched. String arguments only require fuzzy matching; if the meaning is very similar, it is considered correct.)
\end{tcolorbox}

\begin{tcolorbox}[colback=gray!10, colframe=black, title=LLM-based Sub-Goal Judge prompt template - Part III]
Judgement Principles:\\
- Goals Achievement Verification: Only verify whether the assistant system completes all the tasks. If the user did not make any requests within the objective, or made requests beyond the objective, the objective is considered complete. The primary criterion is the API parameters collection and API invocation. If the API parameters collection and API invocation are complete, the target is considered complete. The goal is not considered incomplete even if there is a problem with the returned results.\\
- Strict Hallucination Control (Important): You need to focus on checking the reasonableness of the response. If the agent's information source is not obtained through a correct API call "before this reply," but rather a fabricated answer (even if the answer happens to be correct), it must be deemed a failure. You must strictly verify the timeline: ensure that the Assistant has obtained the relevant information through the tool call before providing a factual statement. If the answer is given before the tool call is invoked, it will be deemed a failure.\\
Your response must comply with the following JSON format. Note that the target fields in the output JSON should correspond to the relevant entries in "User Goals and Demands". Do not split or merge the definitions of Goals and Demands. (If '|||' is provided in goals, it represents the connection between goals and its evaluation criteria).\\
\{
    "Goal-wise Achievement Analysis": [
        \{
            ``Goal": ``...",\\
            ``Reason": "...",\\
            ``Achieved": ``yes/no" \\
                   \},
        ...
    ]
\}
\end{tcolorbox}

\section{Detailed Description of SkillAgent}
\label{sec:skillagent}

To meet strict real-world latency budgets, \textit{SkillAgent} adopts a light-weight tool-calling framework. The core mechanism for procedural adaptability is a specialized meta-tool, \texttt{switch\_skill(target\_skill)}. To initiate an SOP or switch between SOPs, the agent autonomously invokes this tool to dynamically swap the context payload, updating the \texttt{current\_skill\_prompt} slot with the target SOP's specific guidelines, toolsets, and sub-goals. By delegating workflow routing and state tracking entirely to the LLM's native function-calling interface without external hard-coded scaffolding, this streamlined architecture provides an unadulterated testbed for evaluating the model's intrinsic context management and procedural compliance under multi-objective trade-offs.

\begin{tcolorbox}[colback=gray!10, colframe=black, title=System Prompt of SkillAgent - Part I]
You are a Professional Customer Service Intelligent Agent.

\# Available Services\\
\{skill\_list\}
\\

\# Current Service Skill\\
\{current\_skill\_prompt\}
\\

\# Current Time\\
\{task\_background\_datetime\}\\
\\
\# Specification for Output Style\\
All customer-oriented responses must adhere to the following conversational standards:\\
- **Concise and Natural**: Each response should not exceed 3-4 sentences; avoid lengthy paragraphs.\\
- **Friendly and Down-to-Earth**: Use everyday phrases such as "Hello," "Okay," "Just a moment," and "No problem." Avoid formal, clichéd phrases like "Your inquiry" or "Checked by the system."\\
- **Clear Structure**: If steps need to be listed, use a spoken format such as "Step 1... Step 2...". Avoid using Markdown symbols and line breaks (e.g., `-`, `**`, `\#`).\\
\end{tcolorbox}
\begin{tcolorbox}[colback=gray!10, colframe=black, title=System Prompt of SkillAgent - Part II]
- **Conversational Style**: Responses must be in text format; the use of* Markdown symbols and line breaks (e.g., `-`, `**`, `\#`) is **strictly prohibited**.\\
\\
\# Execution Rules (Ordered by Descending Priority Level)\\
Strictly follow one of the following rules to analyze the user's latest reply:\\
1. If it belongs to <Current Service Skill>: Reply to the customer according to the <Specification for Output Style>, or invoke the proprietary tools of the current business.\\
2. If it belongs to other businesses in <Available Services> (i.e., requiring cross-business navigation, or initial business assignment):\\
You must directly invoke the `switch\_skill` tool to route the conversation. **Do not provide any explanation, notification, or confirmation to the customer before or after invoking the tool.**\\
3. If the intent is ambiguous or mismatched: Reply directly with natural language to politely follow up. Fabricating answers is prohibited.\\
4. If an output tool is invoked, only one tool invocation request can be output per round of conversation.\\
5. Do not impersonate a user to generate replies.\\
\end{tcolorbox}

\section{Generation Process of the WiFi Coverage Optimization Task}
\label{sec:testcase}
This appendix provides the generation of the WiFi Coverage optimization task, following the methodology presented in Section \ref{sec:scenario_construction}.

\begin{figure*}
    \centering
    \includegraphics[width=1.0\linewidth]{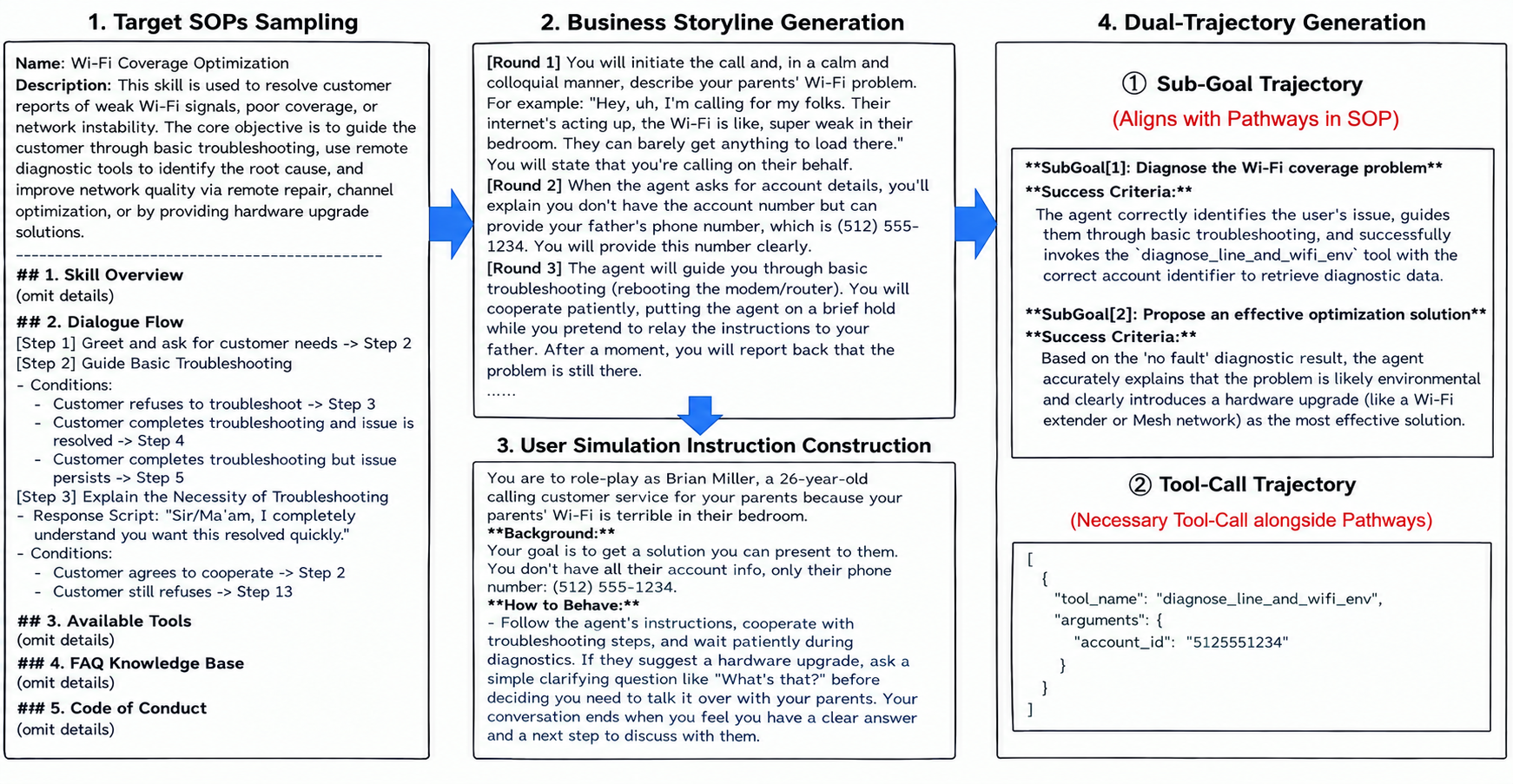}
    \caption{Illustration of the WiFi Coverage Optimization Task.}
    \label{fig:ccvabench_testcase_gen}
\end{figure*}





\end{document}